\makeatletter\def\input@path{{./}{RtR_Arr/}}\makeatother
\documentclass[11pt]{article}

\usepackage[preprint]{acl}

\usepackage{times}
\usepackage{latexsym}
\usepackage[T1]{fontenc}
\usepackage[utf8]{inputenc}
\usepackage{microtype}
\usepackage{inconsolata}
\usepackage{graphicx}
\graphicspath{{figures/}{RtR_Arr/figures/}}

\usepackage{subcaption}
\usepackage{booktabs}
\usepackage{adjustbox}
\usepackage{xcolor}
\usepackage{amsmath}
\usepackage{amssymb}
\usepackage{mathtools}
\usepackage{amsthm}
\theoremstyle{plain}
\newtheorem{proposition}{Proposition}
\usepackage[capitalize,noabbrev]{cleveref}

\title{Remask to Repair: Efficient Test-Gated Edit-First Code Repair for Diffusion and Autoregressive Models}

\author{Tal Oved \quad Lior Wolf \\ Tel Aviv University}

\begin{document}
\maketitle

\begin{abstract}
Code repair can edit suspicious lines or rewrite the whole function. We introduce Remask to Repair (RtR), a test-gated cascade over
repair operators: it edits the most suspicious lines first and rewrites only when no edit passes the visible
tests. An exact decomposition shows when this beats rewriting: when accepted edits are more often right than the rewrite on the same bugs. The policy is native to masked diffusion language models (DLMs), where locating, editing and writing code are
one masked-prediction operation. We locate suspicious lines by the DLM's own masked reconstruction and fill them with a length-free filler learned from bugs in its own correct programs, a self-improvement step that
needs no human repairs. On HumanEvalFix (hidden tests), RtR repairs 69.7\% of bugs at 9.9 sequential forwards with a LLaDA code model (mean of three filler seeds), against 58.5\% at 22.2 for test-gated rewriting, and is the best DLM repair method on average
over four benchmarks and three backbones. RtR runs on top of any model that can edit and rewrite: with Qwen2.5-Coder-7B fill-in-the-middle edits and up to five Qwen2.5-Coder-7B-Instruct rewrites, it repairs 93.9\% of HumanEvalFix in 5.7 seconds per bug, against 93.3\% in 14.9 seconds for rewriting alone.

Code is available at: \url{https://github.com/TalOved1/RtR}
\end{abstract}

\section{Introduction}
\begin{figure*}[t]
  \centering
  \includegraphics[width=\textwidth]{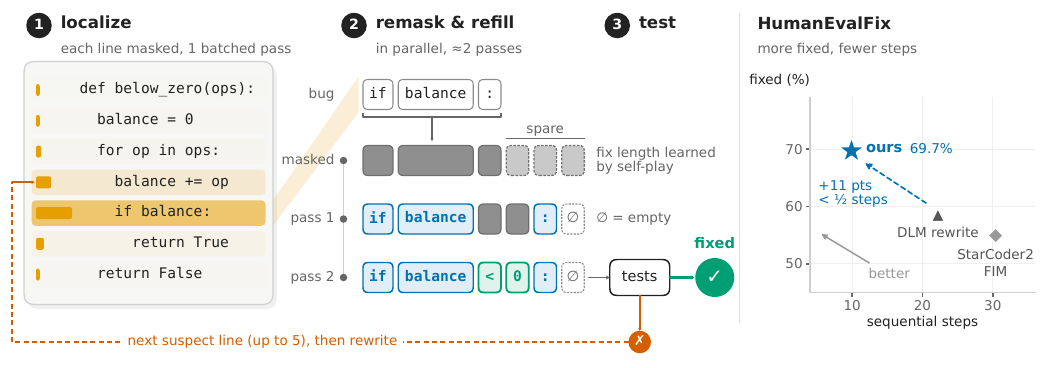}
  \caption{Remask to repair. (1) The DLM masks each line in turn and scores how well it reconstructs it, all lines
  in one batched forward pass. (2) The most suspicious line is remasked with spare slots and refilled in parallel.
  Spare slots may stay empty ($\emptyset$), and the self-play filler learns how many to use. (3) The visible tests
  accept the first edit that passes. Otherwise the next suspect line is tried, and after five failed edits the function
  is rewritten. Right: on HumanEvalFix this policy fixes 11 points more bugs than test-gated rewriting with less than half the
  sequential steps (steps include localization, every attempt and the fallback rewrite).}
  \label{fig:teaser}
\end{figure*}
Most code is now written with the help of language models \citep{lozhkov2024starcoder2,hui2024qwen25coder}, and much of it fails a test on the first try \citep{liu2023evalplus,jimenez2024swebench}. Repair is
therefore a frequent operation, and its cost matters as much as its success rate. With an autoregressive model the
usual repair is a rewrite: the model reads the failing function and writes a new one, token by token \citep{xia2023apr,chen2024selfdebug,olausson2024selfrepair}. Even
fill-in-the-middle \citep{bavarian2022fim}, which keeps the surrounding code, still generates the missing span one token at a time.

Masked diffusion language models (DLMs) \citep{austin2021d3pm,lou2024sedd,sahoo2024mdlm,nie2025llada,ye2025dream} change this. A DLM generates by repeatedly predicting all masked positions and
committing the confident ones, so it can fill many positions in one forward pass \citep{wu2025fastdllm, zoabi2026mean, oved2026measured}. Editing is the same operation:
mask the suspect span and fill it (\cref{fig:teaser}). The cost of such an edit depends on the span, not on the length of the program,
and with a fast commit rule a one-line edit takes one to three forwards. A DLM can therefore afford to try many edit
locations for the price of one rewrite.

Three problems stand between this observation and a working repair method. The model must find the bug, a fix rarely
has the length of the line it replaces, and an edit that looks right can be wrong. Corrective DLMs re-mask
low-confidence tokens in place \citep{zhang2025cdlm}, and variable-length infilling lets the model choose the length of
a span \citep{wu2026dreamon,pill2026}. Neither searches over locations under tests, and neither learns from the model's
own mistakes. RtR answers the three problems with a localizer read from the model's own masked reconstruction, a filler
that learns the fix length from bugs the model makes in its own programs, in the spirit of self-improvement from
self-generated data \citep{zelikman2022star,yasunaga2021bifi}, and a test gate. To our knowledge, RtR is the first test-gated repair method built on the DLM's native edit. Its gains
have a simple cause that \cref{prop:rtr} makes measurable: on HumanEvalFix, edits that pass the visible tests are right
86\% to 94\% of the time with all five models we test, more often than a rewrite on the same bugs, so trying them first adds repairs while it saves
steps. RtR therefore runs on top of any repair model, diffusion or autoregressive.
\newpage
We turn this into a repair method and measure where it pays off. Our findings are:
\begin{itemize}
  \item \textbf{Edits are the cheapest repair operator for localized bugs.} With the tests checking each candidate,
  in-place search over the five most suspicious lines repairs 58.5\% of HumanEvalFix at 6.7 sequential forwards, as many as five
  test-gated rewrites by the same model at 22.2 forwards.
  \item \textbf{Edit first, then rewrite.} Edits and rewrites fix different bugs. Trying edits first and rewriting
  only when no edit passes repairs 69.7\% at 9.9 forwards and 71.1\% at 11.8, the best DLM result at every budget we test from six forwards up
  (\cref{fig:pareto}). It matches or beats rewriting in every bug type and size on HumanEvalFix with LLaDA, always with fewer forwards.
  \item \textbf{The model teaches itself the fill (self-improvement).} A DLM fills a fixed number of masks, and a fix rarely has the
  length of the buggy line. We give the span spare masks and teach the model to fill the rest with its end token. The
  training data come from the model itself: it re-samples lines of its own correct programs, and the unit tests keep
  the re-samples that break the program. This raises known-location repair from 48.2\% to 63.4\% on HumanEvalFix.
  \item \textbf{The result holds across bug sources, backbones and model types.} On QuixBugs and on localized failures of five code generators (three DLMs and two autoregressive models), RtR repairs more
  than rewriting at fewer forwards. With Dream-Coder-7B and DiffuCoder-7B as the backbone it does so on HumanEvalFix,
  QuixBugs and the AI-written failures (significantly on the AI-written failures). On top of Qwen2.5-Coder-7B, with its fill-in-the-middle edits and up to five Qwen2.5-Coder-7B-Instruct
  rewrites, RtR repairs 93.9\% of HumanEvalFix in 5.7 seconds per bug, against 93.3\% in 14.9 seconds for rewriting alone, and
  with DeepSeek-Coder-6.7B it repairs more bugs than rewriting on average in less than half the time.
\end{itemize}

\section{Method}
\paragraph{Setting.} We are given the problem description, its visible tests, and a function that fails
them. A repair succeeds if the returned function passes the hidden tests. Cost is the number of sequential model
forwards, which sets latency within a model family; across families we also report seconds
(\cref{tab:time}). We write a program as its lines $x = (x^1, \dots,
x^n)$ and the problem description as $q$. For a line $j$, $x^{-j}$ is the program with line $j$ replaced by masks, and
$p_\theta$ is the DLM.

\paragraph{In-place edits with a length-free fill.} To edit line $j$ we replace its tokens by $m = |x^j| + s$ masks
($s = 12$) and let the model fill them with a parallel commit rule (each forward commits the most confident positions
by a fixed threshold rule, at least one). Positions the model fills with its end token are removed, so the edit can be
shorter than the span. This removes the length search that fixed-length infilling needs: with a search over four
lengths, known-location repair costs 13.0 forwards for 50.6\% (\cref{tab:fill}). A fix $y$ with $|y| \le m$ is written as
$y\,\emptyset^{m-|y|}$, the line followed by end tokens $\emptyset$, so one canvas holds fixes of every length up to $m$:
\begin{equation}
\label{eq:padded}
p_\theta(y \mid x^{-j}, q) = p_\theta\big(y\,\emptyset^{m-|y|} \mid x^{-j}, q\big).
\end{equation}
A fill that instead fixes the length must try each candidate length, and pays one fill per length.

\paragraph{Localization.} We score each line by masking it alone and taking the mean log-probability of its tokens
under the model,
\begin{equation}
\label{eq:score}
s_j = \frac{1}{|x^j|} \sum_{i=1}^{|x^j|} \log p_\theta\big(x^j_i \mid x^{-j}, q\big),
\end{equation}
where $x^j_i$ is the $i$-th token of line $j$. A low $s_j$ means the model would not have written this line here. The least likely lines are the suspects. All lines can be scored in one batched forward. The bug line
is among the three most suspicious lines for 91\% of HumanEvalFix bugs.

\paragraph{Test-gated edit-first repair.} We fill the $k$ most suspicious lines one at a time and stop at the first
candidate that passes the visible tests. If none passes, we rewrite the function: the model reads the problem and the
failing function and generates a new one, again checked by the visible tests. Only the selected candidate is graded by
the hidden tests; if the rewrite also fails the visible tests, the bug counts as unrepaired. We call the whole policy Remask to Repair (RtR). RtR rewrites once by default; RtR, five rewrites allows up to five, the budget of the rewrite baseline, and stops at the first that passes.

\begin{proposition}[Edit first, then rewrite]
\label{prop:rtr}
For a bug, let $V$ be the event that one of the $k$ edits passes the visible tests, $E$ the event that the first such
edit passes the hidden tests, and $W$ the event that the rewrite passes them, so that $P(W)$ is the rewrite's accuracy. Then
\begin{equation}
\label{eq:gain}
\begin{split}
&\mathrm{Acc}(\mathrm{RtR}) - P(W) \\
&\quad = P(V)\,\big[P(E \mid V) - P(W \mid V)\big].
\end{split}
\end{equation}
If an edit costs $c_e$ forwards, a rewrite costs $c_w$, and $A$ edits are tried, RtR costs on average
\begin{equation}
\label{eq:cost}
\mathbb{E}[C] = 1 + c_e\,\mathbb{E}[A] + P(\neg V)\, c_w .
\end{equation}
\end{proposition}

\begin{proof}
RtR returns the first edit that passes the visible tests and otherwise the rewrite, so
$\mathrm{Acc}(\mathrm{RtR}) = P(V \cap E) + P(\neg V \cap W)$. Subtracting
$P(W) = P(V \cap W) + P(\neg V \cap W)$ gives \eqref{eq:gain}. The cost counts one
localization forward, $A$ edits, and a rewrite only when no edit passes.
\end{proof}

In words, RtR repairs more bugs than a rewrite exactly when an accepted edit is more often right than a rewrite on the
same bugs, and it is cheap when edits are cheap and often accepted. The identity is elementary, and its value is that both
terms can be measured. On HumanEvalFix with the
LLaDA model, an edit passes the visible tests for 70\% of the bugs, 87\% of these accepted edits are correct against
63\% for the rewrite on the same bugs, and \eqref{eq:gain} gives the 16-point gain over one rewrite for
this run. An edit costs 2.6 forwards, a DLM rewrite 8.7, and an autoregressive rewrite hundreds. The fallback
in \eqref{eq:gain} depends only on $V$, which the visible tests decide, so no hidden test enters the decision. The
identity also shows when a cheaper operator hurts if tried first: every wrong acceptance ends the search, and
token-level remasking is accepted with lower precision than line edits (78\% against 87\% on HumanEvalFix). The
proposition does not predict $P(E \mid V)$, which depends on how strong the visible tests are. Neither the policy nor the
proposition depends on the model type: with an autoregressive model, an edit is a fill-in-the-middle call
(\cref{sec:ar}).

\begin{table*}[t]
  \centering
  \caption{Main results. Acc: repair rate (\%, hidden tests). Steps: mean sequential forward passes per bug.
  Test-gated methods pick candidates with the visible tests, with $k=5$ attempts; RtR adds one rewrite
  after five edits, and RtR, five rewrites up to five (the rewrite baseline's budget). CDLM-style remasking re-masks the tokens whose probability is below 0.9 and refills them, for up to
  three rounds, and stops at the first output that passes the visible tests. Average: mean over the four benchmarks. LLaDA on HumanEvalFix and QuixBugs: mean of three filler seeds. AI-written: localized AI-written failures. Bold: the best method for each backbone and benchmark.
  The autoregressive models are separate models, shown with their cost. $^\dagger$The localized AI-written subset is
  defined by this model's fix, so it is not scored on it.}
  \label{tab:all}
  \footnotesize
  \setlength{\tabcolsep}{5pt}
  \begin{adjustbox}{max width=\textwidth}
  \begin{tabular}{lcccccccccc}
    \toprule
    & \multicolumn{2}{c}{HumanEvalFix (164)} & \multicolumn{2}{c}{QuixBugs (27)} & \multicolumn{2}{c}{Mutations (270)} & \multicolumn{2}{c}{AI-written (78)} & \multicolumn{2}{c}{Average} \\
    \cmidrule(lr){2-3} \cmidrule(lr){4-5} \cmidrule(lr){6-7} \cmidrule(lr){8-9} \cmidrule(lr){10-11}
    Method & Acc$\uparrow$ & Steps$\downarrow$ & Acc$\uparrow$ & Steps$\downarrow$ & Acc$\uparrow$ & Steps$\downarrow$ & Acc$\uparrow$ & Steps$\downarrow$ & Acc$\uparrow$ & Steps$\downarrow$ \\
    \midrule
    \multicolumn{11}{l}{\textit{LLaDA-8B code model (dUltra-coding)}} \\
    Rewrite with tests & 58.5 & 22.2 & 25.9 & 29.4 & 80.0 & 13.7 & 30.8 & 25.2 & 48.8 & 22.6 \\
    Self-repair with feedback & 50.0 & 33.4 & 22.2 & 32.6 & 74.8 & 18.2 & 35.9 & 25.5 & 45.7 & 27.4 \\
    CDLM-style remasking with tests & 26.2 & 3.5 & 14.8 & 4.5 & 70.4 & 2.9 & 7.7 & 5.9 & 29.8 & 4.2 \\
    RtR, edits only (ours) & 58.5 & 6.7 & 45.7 & 8.6 & 52.2 & 7.7 & 38.5 & 8.7 & 48.7 & 7.9 \\
    RtR (ours) & 69.7 & 9.9 & \textbf{54.3} & 12.0 & 83.3 & 11.3 & \textbf{43.6} & 12.7 & 62.7 & 11.5 \\
    RtR, five rewrites (ours) & \textbf{71.7} & 17.2 & \textbf{54.3} & 21.9 & \textbf{85.6} & 15.0 & \textbf{43.6} & 26.6 & \textbf{63.8} & 20.2 \\
    \midrule
    \multicolumn{11}{l}{\textit{Dream-Coder-v0-Instruct-7B}} \\
    Rewrite with tests & 75.0 & 38.3 & 51.9 & 88.9 & 85.2 & 37.6 & 51.3 & 41.9 & 65.9 & 51.7 \\
    Self-repair with feedback & 75.6 & 54.5 & 70.4 & 70.9 & 85.6 & 42.3 & 52.6 & 44.8 & 71.0 & 53.1 \\
    CDLM-style remasking with tests & 41.5 & 3.3 & 18.5 & 4.0 & 86.7 & 2.4 & 14.1 & 5.6 & 40.2 & 3.8 \\
    RtR, edits only (ours) & 61.0 & 6.6 & 63.0 & 7.2 & 63.0 & 8.0 & 57.7 & 10.5 & 61.2 & 8.1 \\
    RtR (ours) & 78.0 & 14.3 & 70.4 & 17.7 & 84.4 & 16.6 & \textbf{67.9} & 18.9 & 75.2 & 16.9 \\
    RtR, five rewrites (ours) & \textbf{82.3} & 21.1 & \textbf{74.1} & 33.9 & \textbf{89.3} & 23.5 & \textbf{67.9} & 32.9 & \textbf{78.4} & 27.8 \\
    \midrule
    \multicolumn{11}{l}{\textit{DiffuCoder-7B-Instruct}} \\
    Rewrite with tests & 61.6 & 83.1 & 59.3 & 80.7 & 75.9 & 67.4 & 32.1 & 98.9 & 57.2 & 82.5 \\
    Self-repair with feedback & 54.9 & 102.5 & 44.4 & 125.3 & 69.6 & 84.5 & 29.5 & 103.4 & 49.6 & 103.9 \\
    CDLM-style remasking with tests & 37.8 & 2.9 & 18.5 & 3.3 & \textbf{86.3} & 2.4 & 14.1 & 6.0 & 39.2 & 3.6 \\
    RtR, edits only (ours) & 65.9 & 6.8 & 59.3 & 7.3 & 60.7 & 8.8 & 53.8 & 12.2 & 59.9 & 8.8 \\
    RtR (ours) & 72.6 & 20.6 & \textbf{63.0} & 20.8 & 75.9 & 25.4 & 57.7 & 33.8 & 67.3 & 25.2 \\
    RtR, five rewrites (ours) & \textbf{77.4} & 30.9 & \textbf{63.0} & 38.5 & \textbf{86.3} & 36.3 & \textbf{59.0} & 62.1 & \textbf{71.4} & 42.0 \\
    \midrule
    \multicolumn{11}{l}{\textit{Autoregressive models}} \\
    StarCoder2-7B FIM with tests & 54.9 & 30.4 & 66.7 & 32.3 & 45.2 & 30.9 & 37.2 & 46.2 & 51.0 & 35.0 \\
    Qwen2.5-Coder-7B FIM with tests & 72.0 & 27.0 & 77.8 & 22.3 & 66.7 & 26.5 & 61.5 & 38.3 & 69.5 & 28.5 \\
    Qwen2.5-Coder-7B-Instruct rewrite with tests & 93.3 & 475.9 & 85.2 & 834.9 & 90.4 & 423.1 & \multicolumn{2}{c}{--$^\dagger$} & \multicolumn{2}{c}{--} \\
    Qwen2.5-Coder-7B-Instruct self-repair with feedback & 93.3 & 384.1 & \textbf{88.9} & 551.9 & 90.4 & 400.2 & \multicolumn{2}{c}{--$^\dagger$} & \multicolumn{2}{c}{--} \\
    Qwen2.5-Coder-7B RtR (ours; FIM edits, Instruct rewrite) & 91.5 & 114.0 & 77.8 & 41.4 & 88.5 & 113.8 & \multicolumn{2}{c}{--$^\dagger$} & \multicolumn{2}{c}{--} \\
    Qwen2.5-Coder-7B RtR, five rewrites (ours) & \textbf{93.9} & 165.4 & 81.5 & 104.4 & \textbf{91.1} & 160.8 & \multicolumn{2}{c}{--$^\dagger$} & \multicolumn{2}{c}{--} \\
    \midrule
    \multicolumn{11}{l}{\textit{DeepSeek-Coder-6.7B (autoregressive)}} \\
    FIM with tests & 62.8 & 29.6 & 63.0 & 32.1 & 59.6 & 29.3 & 52.6 & 49.3 & 59.5 & 35.1 \\
    Instruct rewrite with tests & 87.2 & 477.3 & \textbf{77.8} & 800.5 & 85.9 & 506.6 & 76.9 & 720.8 & 82.0 & 626.3 \\
    Instruct self-repair with feedback & 87.2 & 482.7 & 74.1 & 718.0 & 88.1 & 512.9 & 79.5 & 601.8 & 82.2 & 578.8 \\
    RtR (ours; FIM edits, Instruct rewrite) & 83.5 & 116.4 & 70.4 & 87.6 & 80.0 & 133.3 & 64.1 & 198.0 & 74.5 & 133.8 \\
    RtR, five rewrites (ours) & \textbf{88.4} & 205.0 & 74.1 & 173.8 & \textbf{89.3} & 266.5 & \textbf{82.1} & 448.5 & \textbf{83.5} & 273.4 \\
    \bottomrule
  \end{tabular}
  \end{adjustbox}
\end{table*}

\paragraph{Self-improvement from its own programs.} Out of the box the model does not use the end token inside a span, so
padded fills lose accuracy (\cref{tab:fill}). We train it on lines from its own correct programs (6,107 AceCode
programs \citep{zeng2025acecoder}). For each program we mask up to three code lines and re-sample them at temperature one. When the unit tests
fail on the re-sampled program, the line is a self-play bug (4,408 of 16,214 re-sampled lines). We then train a LoRA
adapter to fill a span of $|x^j| + u$ masks with the original line followed by end tokens, weighting the
self-play bug lines twice. Programs with an index divisible by 20 are held out for evaluation. With $w_j = 2$ for
a self-play bug line and $w_j = 1$ otherwise, and $u$ uniform on $\{0, \dots, 12\}$, the adapter $\phi$ minimizes
\begin{equation}
\label{eq:selfplay}
\mathcal{L}(\phi) = -\,\mathbb{E}_{x, j, u}\Big[ w_j \log p_{\theta,\phi}\big(x^j\,\emptyset^{u} \mid x^{-j}, q\big) \Big],
\end{equation}
where $x$ ranges over the model's own correct programs (for Dream-Coder and DiffuCoder, the LLaDA model's programs
with their own re-sampled lines; \cref{app:repro}) and line $j$ holds $|x^j| + u$ masks. The re-sampled bug is never part of the input; it only marks
which lines get more weight. The targets are lines the
model wrote itself, and the unit tests are the only supervision, so the model improves its own editing without human
repairs or a stronger model.

\section{Experimental setup}
\paragraph{Model.} Our main model is a LLaDA-8B code model (dUltra-coding). We add a LoRA adapter for fast parallel decoding, which
raises its HumanEval pass rate from 21.3\% to 39.6\% with the same decoder, and use the adapted model as the backbone. Edits always use
the self-play filler, with every backbone. Rewrites use the same model without the filler adapter, since the filler slightly lowers
whole-function generation (\cref{sec:limits}). We repeat the method on two other DLMs, Dream-Coder-v0-Instruct-7B
\citep{xie2025dreamcoder} and DiffuCoder-7B-Instruct \citep{gong2025diffucoder}, each with a self-play filler trained on
its own bugs.

\paragraph{Benchmarks.} HumanEvalFix \citep{muennighoff2023octopack} (164 human-written Python bugs) is our main
benchmark; 92\% of its bugs change one or two lines. We also use QuixBugs \citep{lin2017quixbugs} (27 programs with
working tests), held-out self-play bugs (238), and AI-written failures: greedy solutions of six generators to
HumanEval+ and MBPP+ \citep{liu2023evalplus} that fail their visible tests, restricted to localized failures (a
Qwen2.5-Coder-7B fix that passes and changes at most two lines). This leaves 78 failures from five of the generators.
We also build 270 single-line mutation bugs from the HumanEval+ and MBPP+ reference solutions (changed constants,
comparisons, arithmetic and boolean operators), each failing both the visible and the hidden tests.

\begin{figure*}[t]
  \centering
  \includegraphics[width=\textwidth]{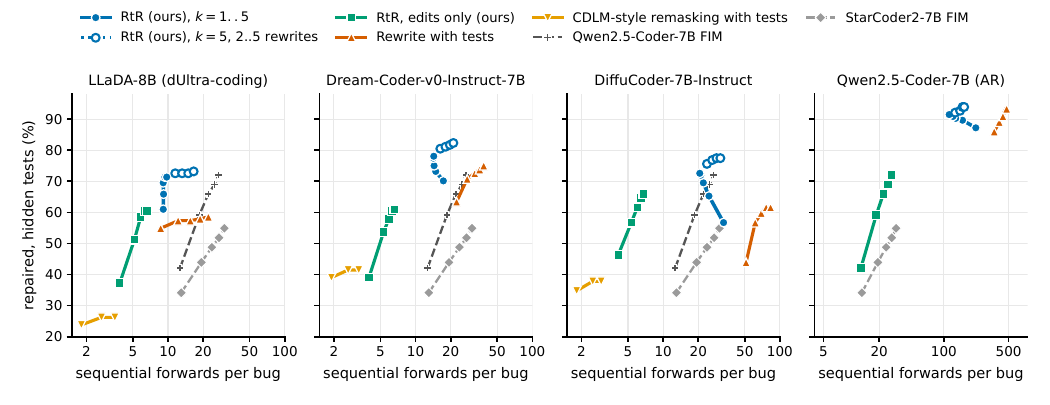}
  \caption{HumanEvalFix: repair rate (hidden tests) against mean sequential forwards, for budgets of one to five attempts, per backbone. RtR's curve runs from right to left: more edit attempts leave fewer bugs to the rewrite, so its repair rate rises while its steps fall. The dotted extension allows up to five rewrites after five edits. RtR is the best DLM method at every budget of six forwards or more with all three backbones; below that, token re-masking can be better. The autoregressive references are the same in every DLM panel. Right: RtR on top of Qwen2.5-Coder-7B (its fill-in-the-middle edits, with its own localizer, then Qwen2.5-Coder-7B-Instruct rewrites) against Instruct rewriting. An autoregressive forward costs less than a diffusion forward, so \cref{tab:time} compares model types in seconds.}
  \label{fig:pareto}
\end{figure*}

\paragraph{Protocol.} Every test-gated method selects candidates with the visible tests (HumanEvalFix example tests,
the first two QuixBugs cases, the base inputs of EvalPlus) and is graded by the hidden tests. Budgets are given as $k$
attempts. Forwards include the localization forward. The slack $s = 12$ and $k = 5$ were set in early HumanEvalFix runs
and kept fixed for every backbone and benchmark. For LLaDA, results on HumanEvalFix, QuixBugs and the self-play
bugs in the abstract, introduction and \cref{tab:all,tab:main,tab:other} are means over three filler seeds; the analyses
(\cref{prop:rtr}'s terms, \cref{fig:pareto}, the strata, timing and significance tests) use the first seed.

\paragraph{Baselines.} Test-gated rewriting by the same DLM; self-repair with the error message
\citep{olausson2024selfrepair}; CDLM-style remasking of low-confidence tokens \citep{zhang2025cdlm}; and
autoregressive fill-in-the-middle with StarCoder2-7B \citep{lozhkov2024starcoder2}, which localizes with its own
per-line likelihood and fills the five most suspicious lines under the same test gate. We add the same
fill-in-the-middle baseline with Qwen2.5-Coder-7B \citep{hui2024qwen25coder}, and Qwen2.5-Coder-7B-Instruct rewriting
the function with tests, and the same pair from DeepSeek-Coder-6.7B \citep{guo2024deepseekcoder}. Self-repair with feedback adds the visible tests' error message to the rewrite prompt. For
the filler we compare with DreamOn \citep{wu2026dreamon} and PILL \citep{pill2026}, the two variable-length infilling
methods for DLMs, each with its released model and default decoding.

\section{Results}

\paragraph{Across benchmarks and backbones.} \Cref{tab:all} collects all benchmarks and backbones. With the LLaDA
model, RtR is the best method on every benchmark, at about half the forwards of test-gated rewriting on average. With all three
backbones, RtR repairs more bugs than rewriting on HumanEvalFix, QuixBugs and the AI-written failures, always with fewer
steps; the gain is significant on the AI-written failures with all three backbones ($p \le 0.002$) and on
HumanEvalFix with LLaDA and DiffuCoder ($p < 0.001$ and $p = 0.01$; exact McNemar tests, \cref{tab:ci}). Mutation bugs change one token of a public reference solution. There, re-masking the unlikely tokens
(CDLM-style) is very effective with Dream-Coder and DiffuCoder (86.7\% and 86.3\% in under three steps), and RtR
matches or beats rewriting with LLaDA and DiffuCoder and is within a point of it with Dream-Coder. A diagnostic
with Dream-Coder shows why: one round of this remasking re-masks a median of three tokens, catches the mutated line
for 95\% of the bugs, and 85\% of its fixes restore the public reference solution exactly. It is a specialist for
one-token substitutions in familiar code (on HumanEvalFix one round repairs 76\% of operator misuse and 6\% of
missing logic), while RtR repairs bugs of every type. Averaged over the
four benchmarks, RtR is the best method for every backbone, and with Dream-Coder it repairs more bugs than
Qwen2.5-Coder-7B fill-in-the-middle (75.2\% against 69.5\%) with fewer steps. With up to five rewrites, the budget of the
rewrite baseline, RtR gains 1.1 to 4.1 more points on average (63.8\%, 78.4\% and 71.4\%), still with fewer steps than
rewriting, and it is the best or tied best DLM method on every benchmark with every backbone. Among the autoregressive baselines, Qwen2.5-Coder-7B-Instruct
repairs the most bugs, with 17 to 70 times the steps of RtR with a DLM; RtR on top of Qwen2.5-Coder-7B matches it with about a third of its steps (\cref{fig:pareto}, right). Qwen2.5-Coder-7B fill-in-the-middle repairs about as many
HumanEvalFix bugs as RtR with LLaDA and DiffuCoder (72.0\%), with 1.3 to 2.7 times the steps. Over three seeds of the self-play filler, RtR
repairs 68.3\% to 71.3\% of HumanEvalFix with LLaDA (mean 69.7\%). Adding the error message to the rewrite (self-repair
with feedback) helps Dream-Coder, most on QuixBugs, and lowers the repair rate of LLaDA on three benchmarks and of DiffuCoder
on all four; RtR matches or
beats it everywhere except mutations with Dream-Coder (84.4\% against 85.6\%), with fewer steps.

\begin{table}[t]
  \centering
  \caption{HumanEvalFix (164 bugs). Repair rate graded by hidden tests, with mean sequential forwards. Test-gated
  methods pick candidates with the visible tests; $k$ is the number of attempts. LLaDA rows: mean of three filler seeds.
  Bold: best DLM method.}
  \label{tab:main}
  \footnotesize
  \setlength{\tabcolsep}{4pt}
  \begin{adjustbox}{max width=\columnwidth}
  \begin{tabular}{lcc}
    \toprule
    Method & Repaired (\%) & Forwards \\
    \midrule
    Rewrite, greedy & 54.9 & 8.7 \\
    Rewrite with tests, $k=5$ & 58.5 & 22.2 \\
    CDLM-style remasking with tests & 26.2 & 3.5 \\
    AR FIM (StarCoder2-7B), $k=5$ & 54.9 & 30.4 \\
    AR FIM (Qwen2.5-Coder-7B), $k=5$ & 72.0 & 27.0 \\
    \midrule
    RtR edits only, $k=3$ & 56.7 & 5.9 \\
    RtR edits only, $k=5$ & 58.5 & 6.7 \\
    RtR, $k=3$, one rewrite & 67.9 & 9.2 \\
    RtR, $k=5$, one rewrite & 69.7 & 9.9 \\
    RtR, $k=5$, two rewrites & 71.1 & 11.8 \\
    RtR, $k=5$, five rewrites & \textbf{71.7} & 17.2 \\
    \bottomrule
  \end{tabular}
  \end{adjustbox}
\end{table}

\paragraph{Main result.} \Cref{tab:main} and \cref{fig:pareto} show HumanEvalFix. In-place search reaches the accuracy
of five test-gated rewrites with less than a third of the forwards. Adding one rewrite after the edits lifts the
repair rate to 69.7\%; with four candidates in all (three edits and one rewrite), RtR repairs 67.9\%,
against 58.5\% for five rewrites. Below eight forwards only edits are affordable, and they reach 58.5\%. Of the bugs fixed by
either method in the first seed, 27 are fixed only by an edit and 24 only by a rewrite, which is why the combination helps.

\paragraph{Where edits help.} \Cref{tab:strata} splits HumanEvalFix by bug size and type. Edits do best on one- and
two-line substitutions (wrong operator, variable, value or call). On bugs that span three or more lines and on excess
logic, rewriting is the better operator, and RtR reaches the rewrite's accuracy because it falls back
to it. In no stratum does RtR lose to rewriting, and in every stratum it uses fewer forwards.

\paragraph{The self-play filler.} Without training, a padded span loses about 20 points against the exact-length
oracle, because the model fills spare masks with code (\cref{tab:fill}). Training on self-play lines recovers two
thirds of the gap at one length and 2.7 forwards. On held-out self-play bugs the known-location fill rises from 59.7\%
to 93.7\%. Inside RtR the filler cuts the steps on HumanEvalFix by a third or more with every backbone (16.4 to 9.9
forwards with LLaDA, 21.0 to 14.3 with Dream-Coder, 33.7 to 20.6 with DiffuCoder). It raises the repair rate with LLaDA
(66.5\% to 69.7\%), keeps it with Dream-Coder (78.0\%) and lowers it with DiffuCoder (79.9\% to 72.6\%).

\paragraph{The filler against variable-length infilling.} \Cref{tab:fillers} swaps the self-play filler for DreamOn or
PILL inside RtR. With our filler RtR repairs as many or more bugs on every benchmark, with three to five times fewer
steps. DreamOn fills a known bug line more accurately on HumanEvalFix (70.1\% against 65.2\%), since it commits one token
per forward, which costs about seven times our steps. In the full search that cost repeats for every attempted line.

\begin{table}[t]
  \centering
  \caption{Where edits help (HumanEvalFix, LLaDA). Repair rate (\%) with mean steps (sequential forward passes) in parentheses; bug types: repair rate only. In-place search and rewriting use $k=5$ attempts.}
  \label{tab:strata}
  \footnotesize
  \setlength{\tabcolsep}{4pt}
  \begin{adjustbox}{max width=\columnwidth}
  \begin{tabular}{lcccc}
    \toprule
    Bugs & $n$ & In-place & Rewrite & RtR \\
    & & Acc (Steps) & Acc (Steps) & Acc (Steps) \\
    \midrule
    1 line & 138 & 64.5 (6.2) & 61.6 (21.0) & \textbf{73.9} (8.9) \\
    2 lines & 13 & 69.2 (6.4) & 46.2 (26.0) & \textbf{76.9} (8.6) \\
    3+ lines & 13 & 7.7 (12.0) & 38.5 (30.3) & 38.5 (20.0) \\
    \midrule
    operator misuse & 25 & 80.0 & 72.0 & \textbf{84.0} \\
    variable misuse & 23 & 65.2 & 60.9 & \textbf{87.0} \\
    value misuse & 44 & 68.2 & 61.4 & \textbf{77.3} \\
    function misuse & 8 & 62.5 & 50.0 & \textbf{62.5} \\
    missing logic & 33 & 39.4 & 39.4 & \textbf{51.5} \\
    excess logic & 31 & 51.6 & 64.5 & 64.5 \\
    \bottomrule
  \end{tabular}
  \end{adjustbox}
\end{table}

\begin{table}[b]
  \centering
  \caption{Known-location fill on HumanEvalFix (no tests). The self-play filler removes the length search.}
  \label{tab:fill}
  \footnotesize
  \setlength{\tabcolsep}{4pt}
  \begin{adjustbox}{max width=\columnwidth}
  \begin{tabular}{lcc}
    \toprule
    Fill at the bug line & Repaired (\%) & Forwards \\
    \midrule
    Exact length (oracle), untrained & 70.1 & 2.5 \\
    Length search (4 lengths), untrained & 50.6 & 13.0 \\
    Padded, untrained & 48.2 & 4.5 \\
    Padded, self-play filler & \textbf{63.4} & 2.7 \\
    \bottomrule
  \end{tabular}
  \end{adjustbox}
\end{table}

\paragraph{RtR with an autoregressive model.}\label{sec:ar} The policy needs only an edit operator, a localizer and a
rewrite. With Qwen2.5-Coder-7B fill-in-the-middle edits (its own left-to-right localizer) and a Qwen2.5-Coder-7B-Instruct
rewrite, RtR repairs 91.5\% of HumanEvalFix, 77.8\% of QuixBugs and 88.5\% of mutations (\cref{tab:all}), taking 4.0 seconds per HumanEvalFix bug against 14.9 for five test-gated rewrites (\cref{tab:time}). \Cref{prop:rtr} holds too: edits pass visible tests for 76\% of the bugs, and 94\% of those are right against 87\% for one rewrite.
With up to five rewrites, the rewrite baseline's budget, RtR repairs 93.9\% of HumanEvalFix and 91.1\% of the
mutations, against 93.3\% and 90.4\% for rewriting alone, with about a third of the steps and 5.7 against 14.9 seconds
per HumanEvalFix bug (\cref{fig:pareto}, right). On the 27 QuixBugs programs it repairs 81.5\% against 85.2\%. With
DeepSeek-Coder-6.7B \citep{guo2024deepseekcoder} (base fill-in-the-middle, Instruct rewrites), RtR with five rewrites
repairs 83.5\% on average over the four benchmarks, against 82.0\% for rewriting and 82.2\% for self-repair with
feedback, in 7.8 against 17.2 seconds per bug. It repairs more bugs on HumanEvalFix, the mutations and the AI-written
failures, and one QuixBugs bug fewer. RtR thus sits on top of a repair model, diffusion or autoregressive.

\paragraph{Wall-clock time.} In seconds (\cref{tab:time}), RtR is 1.8 to 5.7 times faster than test-gated rewriting
with the same DLM, and 4 to 9 times faster than the rewrite of Qwen2.5-Coder-7B-Instruct. With five rewrites it is
still 1.3 to 2.6 times faster than rewriting with every backbone, the autoregressive ones included, and repairs more bugs.
Prompt-lookup decoding \citep{saxena2023pld,somasundaram2025pldplus}, a form of speculative decoding \citep{leviathan2023speculative} that drafts
tokens by copying them from the prompt, halves the time of five Qwen2.5-Coder-7B-Instruct rewrites (7.7 against 14.9
seconds). With it on for every generation, RtR with five rewrites is still 2.2 times faster (3.4 seconds) and repairs
92.1\% against 90.9\%; its batched verification changes some outputs, so both repair rates move by up to 2.4 points. Against autoregressive
fill-in-the-middle, fewer steps do not mean less time, because its steps are cheaper: an RtR edit takes about as long as
a fill-in-the-middle repair (1.1 to 1.5 against 1.2 seconds), and RtR's extra repairs come from its fallback rewrite.
Turning key-value caching on or off changes the time of either model type by less than 10\% at these lengths.

\paragraph{Other bug sources.} \Cref{tab:other} reports QuixBugs, held-out self-play bugs, and localized AI-written
failures. RtR beats test-gated rewriting on all three. The self-play bugs also served to choose the repair ladder
below, so we report them as a selection set. On all 1,053 AI-written failures, unfiltered, RtR repairs 14.4\%
at 17.6 forwards against 11.5\% at 34.1 for rewriting. On QuixBugs, StarCoder2 fill-in-the-middle
overtakes it at more than twice the forwards. Its advantage comes from the fill at the known bug line (74.1\% against
51.9\%, against 67.1\% and 63.4\% on HumanEvalFix). QuixBugs consists of classic algorithms that have been public on
GitHub since 2017, so a stronger prior from code pretraining is a likely factor.

\paragraph{Ablations.}\label{sec:ablations} A random choice of lines in place of the localizer lowers the repair rate on the full set of 1,053 AI-written failures
from 8.8\% to 5.5\%. Training the filler without the self-play bug lines gives similar results on those failures.
A second self-play round, with the trained filler as the bug maker, produces few new bugs (1.7\% of re-sampled lines
break the tests, against 27\% in the first round) and does not improve repair. On HumanEvalFix, random lines repair
47.6\% of the bugs against 60.4\% with the localizer, at the same cost. Without the bug lines the filler repairs 58.5\%
against 60.4\%, and both fill 63.4\% of the bugs at the known line, so most of the gain comes from training on the
model's own lines. We also tested a cheaper first rung, test-gated token remasking (the CDLM-style baseline),
before or after the line edits, with a threshold in $\{0.5, 0.7, 0.9\}$ and up to three rounds. We chose among these
ladders on the self-play selection set with a pre-fixed rule (highest repair rate, ties within 0.5 points
broken by fewer steps). Trying tokens first lowers the repair rate from 92.4\% to between 84.9\% and 87.8\%, because
its edits pass the visible tests with lower precision and end the search (\cref{prop:rtr}). Trying them after the line
edits adds at most 0.5 points for 10\% more steps. RtR therefore keeps line edits, then one rewrite.

\begin{table}[t]
  \centering
  \caption{Other bug sources: repair rate (\%, hidden tests) with mean steps (sequential forward passes) in parentheses. $^\ddagger$Held-out self-play bugs, used as the
  selection set for the repair ladder (\cref{sec:ablations}), so not a test set.}
  \label{tab:other}
  \footnotesize
  \setlength{\tabcolsep}{4pt}
  \begin{adjustbox}{max width=\columnwidth}
  \begin{tabular}{lccc}
    \toprule
    & QuixBugs & Self-play$^\ddagger$ & AI-written \\
    & (27) & (238) & (78) \\
    & Acc (Steps) & Acc (Steps) & Acc (Steps) \\
    \midrule
    Rewrite with tests, $k=5$ & 25.9 (29.4) & 89.9 (5.0) & 30.8 (25.2) \\
    RtR edits only & 45.7 (8.6) & 73.5 (3.8) & 38.5 (8.7) \\
    RtR, one rewrite & 54.3 (12.0) & 92.7 (4.5) & \textbf{43.6} (12.7) \\
    RtR, two rewrites & 54.3 (14.4) & \textbf{93.4} (4.6) & \textbf{43.6} (16.2) \\
    AR FIM (StarCoder2-7B), $k=3$ & 51.9 (24.7) & & 24.4 (26.8) \\
    AR FIM (StarCoder2-7B), $k=5$ & \textbf{66.7} (32.3) & & 37.2 (46.2) \\
    \bottomrule
  \end{tabular}
  \end{adjustbox}
\end{table}

\begin{table}[t]
  \centering
  \caption{The filler inside RtR (Dream-Coder family). Repair rate (\%) with mean steps (sequential forward passes) in parentheses. Known line:
  one fill at the bug region of HumanEvalFix (ours and DreamOn start from the buggy region's length, PILL predicts it). RtR: localizer, five test-gated
  edits, then the same Dream-Coder rewrite. PILL runs on Dream-Coder-v0-Base-7B, its supported backbone.}
  \label{tab:fillers}
  \footnotesize
  \setlength{\tabcolsep}{3pt}
  \begin{adjustbox}{max width=\columnwidth}
  \begin{tabular}{lccccc}
    \toprule
    & Known line & \multicolumn{4}{c}{RtR} \\
    \cmidrule(lr){2-2} \cmidrule(lr){3-6}
    Filler & HumanEvalFix & HumanEvalFix & QuixBugs & Mutations & AI-written \\
    & Acc (Steps) & Acc (Steps) & Acc (Steps) & Acc (Steps) & Acc (Steps) \\
    \midrule
    Self-play filler (ours) & 65.2 (3.1) & \textbf{78.0} (14.3) & \textbf{70.4} (17.7) & \textbf{84.4} (16.6) & \textbf{67.9} (18.9) \\
    DreamOn & \textbf{70.1} (21.4) & 75.6 (47.9) & 59.3 (68.4) & \textbf{84.4} (53.5) & 64.1 (97.2) \\
    PILL & 47.0 (19.3) & 69.5 (48.4) & 48.1 (67.4) & 77.0 (52.4) & 57.7 (70.3) \\
    \bottomrule
  \end{tabular}
  \end{adjustbox}
\end{table}
\begin{table}[t]
  \centering
  \caption{Wall-clock time on HumanEvalFix: repair rate (\%) and seconds per bug, at batch size one on one A100
  GPU, including the visible-test runs. LLaDA: first filler seed. Each row compares our two RtR variants with test-gated
  rewriting by the same model; bold: the best value in each row. For the autoregressive models, RtR edits with the base
  model's fill-in-the-middle and rewrites with its Instruct model, the model of the baseline. For reference,
  fill-in-the-middle with tests alone repairs 72.0\% in 1.2 seconds with Qwen2.5-Coder-7B, 62.8\% in 1.8 seconds with
  DeepSeek-Coder-6.7B and 54.9\% in 2.0 seconds with StarCoder2-7B.}
  \label{tab:time}
  \footnotesize
  \setlength{\tabcolsep}{3.5pt}
  \begin{adjustbox}{max width=\columnwidth}
  \begin{tabular}{lcccccc}
    \toprule
    & \multicolumn{2}{c}{Baseline} & \multicolumn{4}{c}{Ours} \\
    \cmidrule(lr){2-3} \cmidrule(lr){4-7}
    & \multicolumn{2}{c}{Rewrite with tests} & \multicolumn{2}{c}{RtR} & \multicolumn{2}{c}{RtR, five rewrites} \\
    \cmidrule(lr){2-3} \cmidrule(lr){4-5} \cmidrule(lr){6-7}
    Backbone & Acc$\uparrow$ & Sec.$\downarrow$ & Acc$\uparrow$ & Sec.$\downarrow$ & Acc$\uparrow$ & Sec.$\downarrow$ \\
    \midrule
    LLaDA-8B & 58.5 & 22.9 & 71.3 & \textbf{4.0} & \textbf{73.2} & 10.8 \\
    Dream-Coder-7B & 75.0 & 2.8 & 78.0 & \textbf{1.6} & \textbf{82.3} & 2.1 \\
    DiffuCoder-7B & 61.6 & 6.3 & 72.6 & \textbf{2.5} & \textbf{77.4} & 3.5 \\
    Qwen2.5-Coder-7B (AR) & 93.3 & 14.9 & 91.5 & \textbf{4.0} & \textbf{93.9} & 5.7 \\
    DeepSeek-Coder-6.7B (AR) & 87.2 & 13.0 & 83.5 & \textbf{4.1} & \textbf{88.4} & 6.5 \\
    \bottomrule
  \end{tabular}
  \end{adjustbox}
\end{table}

\section{Related work}
\paragraph{Repair with masked and diffusion models.} Cloze-style repair masks a suspect line and fills it with a masked
language model, validated by tests \citep{xia2022alpharepair}, and the likelihood of a line under a language model
flags buggy code \citep{ray2016naturalness}. Corrective DLMs train a diffusion model to undo synthetic
token corruptions and remask low-confidence tokens \citep{zhang2025cdlm}, and remasking samplers revise tokens during generation
\citep{wang2025remdm}. Variable-length and length-free infilling
for DLMs \citep{wu2026dreamon,pill2026,havasi2025editflows} address the length problem for general infilling. None of these searches over locations under tests or falls back to a rewrite; RtR does both, with the DLM's own
reconstruction as its localizer and a fill length the model learns itself, and we measure it in sequential forwards and in seconds against
rewriting and autoregressive fill-in-the-middle.
\paragraph{Self-generated bugs.} Training repair models on synthetic or self-generated bugs is common
\citep{yasunaga2021bifi,ye2022selfapr,pham2025swesynth}; self-play between a bug maker and a fixer has been studied for
autoregressive models \citep{choi2026asp}. Here one DLM makes the bugs with the same remask operation it later repairs
with.
\paragraph{Editing versus regenerating.} For autoregressive models, infilling is cheaper per attempt than writing the
whole function and the two fix different bugs \citep{xia2023apr}. Diffusion models make each edit attempt a constant
number of parallel forwards, which changes the trade-off in favour of searching over edits. Cost cascades try cheaper
models first \citep{chen2023frugalgpt}, and conversational and agentless repair iterate rewrites or localize before
editing \citep{xia2024chatrepair,xia2024agentless}. RtR is a cascade over the repair operators of one model, gated by
tests, with an exact account of when it wins (\cref{prop:rtr}).

\section{Conclusion}
RtR repairs code by editing the most suspicious lines first and rewriting only when no edit passes the tests.
With three DLM backbones it is the best DLM repair method on average over four benchmarks, with fewer steps than
rewriting. On top of two autoregressive code models it repairs as many HumanEvalFix bugs as their strongest test-gated
rewriting, or more, in at most half the time. The policy improves both model types, so it is general and not tied to
one kind of model. Its parts, a localizer, an in-place edit, a check and a fallback, apply to any output that can be
checked automatically, and extending RtR to text editing and refinement is a natural next step.

\newpage
\section{Limitations}
\label{sec:limits}
Our method proposes local edits. Bugs that span several lines need other tools; rewriting is the natural fallback and
our policy uses it, and dedicated methods for non-local bugs are future work. The self-play filler slightly lowers
whole-function generation, so we keep it as a separate adapter for edits. A second self-play round did not improve
repair. On QuixBugs, a strong autoregressive code model fills known bug lines better than our DLM. With DiffuCoder,
the self-play filler cuts the steps of an edit more than threefold and lowers its HumanEvalFix repair rate (72.6\% against
79.9\% with the untrained model). On single-token mutations of public reference code, re-masking unlikely tokens
repairs more bugs than line edits. Our DLM backbones are weaker coders than Qwen2.5-Coder, so their absolute repair rates
are lower; we compare methods within a backbone, and on Qwen2.5-Coder itself RtR matches rewriting in about a third of the time.

\section*{Ethical Considerations}
RtR repairs code under tests and adds no new model capability. All models and benchmarks we use are public
and used under their licenses, the self-play data are generated by the models from public AceCode programs, and no
personal data or human annotators are involved. As with any generated code, a repair that passes the visible tests can
still be wrong, so it should be reviewed before it is deployed.

\bibliography{repair}

\newpage
\appendix
\section{Reproducibility details}
\label{app:repro}
Code is available at: \url{https://github.com/TalOved1/RtR}

\paragraph{Models.} The LLaDA-8B code model is dUltra-coding with a LoRA adapter for fast parallel decoding;
Dream-Coder-v0-Instruct-7B and DiffuCoder-7B-Instruct are used as released. All runs use bf16 on one A100-80GB GPU.

\paragraph{Parallel fill.} Every fill (edits, token re-masking and DLM rewrites) uses one commit rule. The masked
positions are ranked by the probability of their most likely token, and the $j$ most likely are committed, where $j$
is the largest index whose probability is at least $1 - 0.95/(j+2)$; at least one position is committed per forward.
In edits the end token is allowed and marks an empty slot, which is removed from the output.

\paragraph{Edits and localization.} A suspect line $j$ is replaced by $|x^j| + 12$ masks. The localizer scores every
non-empty line of the buggy function with that line masked (\cref{eq:score}). All lines are scored in one batched
forward (chunks of eight masked copies), counted as one step. RtR tries the five lowest-scoring lines. The slack $s = 12$ and $k = 5$ were set in early
HumanEvalFix runs and then kept fixed for every backbone and benchmark.

\paragraph{Rewrites.} The prompt holds the problem, the buggy function and ``The function above has a bug. Fix it.'', in
the model's chat format, followed by ``Write a complete Python solution. Put your code in a python code block.'' The
first rewrite is greedy and later ones are sampled at temperature 0.7 with fixed seeds. LLaDA decodes with a
multi-block parallel decoder (blocks of 32 tokens and the rule above). Dream-Coder and DiffuCoder fill the whole
512-token answer with the rule above. Self-repair with feedback adds ``It fails a test with this error:'' and the last
400 characters of the visible tests' error output. RtR falls back to the greedy rewrite of the backbone without the
filler adapter; RtR, five rewrites falls back to the same five rewrites as the rewrite baseline.

\paragraph{Self-play filler.} The source programs are the 6,107 AceCode programs that the LLaDA model solves; Dream-Coder
and DiffuCoder reuse the same programs, and their re-sampled lines and bugs are their own. In each program up to three
code lines are re-sampled at temperature one with $|x^j| + u$ masks, $u$ uniform on $\{0, \dots, 12\}$. A re-sample whose
program fails the tests is a self-play bug: 4,408 of 16,214 re-sampled lines for LLaDA, 3,784 of 16,223 for Dream-Coder
and 3,180 of 16,220 for DiffuCoder. The filler is a LoRA adapter of rank 64 on the attention and MLP projections,
trained with AdamW at learning rate $2 \times 10^{-5}$, bf16, gradient clipping at 1, micro-batches of 4 with 8
accumulation steps, for two epochs of \cref{eq:selfplay} (bug lines weighted twice). Programs whose index is divisible by
20 are held out; their self-play bugs (238 for LLaDA) form the selection set.

\paragraph{Benchmarks.} HumanEvalFix \citep{muennighoff2023octopack}: 164 Python bugs; visible tests are its example
tests. QuixBugs \citep{lin2017quixbugs}: the 27 Python programs whose tests run; visible tests are the first two cases.
Mutations: for each HumanEval+ and MBPP+ problem \citep{liu2023evalplus} whose reference is a single function, code lines
are visited in a fixed random order, and the first mutation that parses and fails both the visible tests (the base
inputs) and the hidden tests (base and plus inputs) is kept. A mutation swaps an arithmetic or comparison operator or
\texttt{and}/\texttt{or}, changes an integer constant by one, or removes a \texttt{not}. This gives 270 bugs (146 from
HumanEval+ and 124 from MBPP+; 125 constants, 72 comparisons, 62 arithmetic operators and 11 boolean or negation
changes). AI-written failures: greedy solutions to 531 HumanEval+ and MBPP+ problems by six generators (our LLaDA
backbone, dUltra-coding, LLaDA-8B-Instruct, Qwen2.5-Coder-7B-Instruct, Qwen2.5-Coder-1.5B-Instruct and StarCoder2-7B)
that fail the visible tests, at most 100 per generator and dataset. A failure is localized if the greedy fix of
Qwen2.5-Coder-7B-Instruct passes the hidden tests and changes at most two lines. Two such failures were dropped because
the fix failed our test harness, which leaves 78, from five generators (none from StarCoder2), 36 from HumanEval+ and 42
from MBPP+. The problem is given as comment lines above the code, so fill-in-the-middle models see it too.

\paragraph{Baselines.} CDLM-style remasking re-masks the code tokens whose probability is below 0.9 and refills them at
fixed length with the backbone's filler, one scoring forward plus the fill per round, for up to three rounds, stopping
at the first output that passes the visible tests. Autoregressive fill-in-the-middle (StarCoder2-7B, Qwen2.5-Coder-7B,
DeepSeek-Coder-6.7B)
uses each model's FIM format, greedy decoding and up to 96 new tokens, and stops at an end token, after two lines, or
when the output repeats the first line of the suffix. It localizes with the mean log-probability of each line's tokens
given the left context (one forward) and fills the five lowest lines under the same test gate.
Qwen2.5-Coder-7B-Instruct rewrites in its chat format with up to 768 new tokens, and DeepSeek-Coder-6.7B-Instruct in
its own chat template with its default system prompt. Prompt-lookup decoding drafts 10 tokens per step (the
\texttt{prompt\_lookup\_num\_tokens} option of Hugging Face Transformers). An autoregressive attempt counts one
prefill plus one step per generated token. DreamOn-v0-7B runs its released generation code with its defaults
(temperature 0, entropy order, one token per forward, up to 64 new tokens), starting from the replaced line's token
count. PILL runs its released probes for Dream-Coder-v0-Base-7B (the multi-line probe at the known line, the single-line
probe for edits) with candidate radius 2 and its syntax filter. Forwards of DreamOn and PILL are counted with a hook on
the model.

\paragraph{Protocol, time and statistics.} Every test-gated method returns the first candidate that passes the visible
tests, and only that candidate is graded by the hidden tests; RtR's fallback depends only on the visible tests. Steps
count every sequential forward: the localizer (one), each fill and the rewrite. Wall-clock times are measured at batch
size one on one A100-80GB GPU with the GPU synchronized, and include running the visible tests but not the hidden
grading. The repair ladder (\cref{sec:ablations}) was chosen among 19 candidates on the selection set, with the rule
fixed before any result. \Cref{tab:ci} gives paired bootstrap 95\% intervals (10,000 resamples of bugs) and exact McNemar
p-values for RtR against test-gated rewriting with the same model.

\begin{table*}[t]
  \centering
  \caption{RtR minus test-gated rewriting with the same model (repair-rate points), with paired bootstrap 95\%
  intervals and exact McNemar p-values.}
  \label{tab:ci}
  \footnotesize
  \begin{adjustbox}{max width=\textwidth}
  \begin{tabular}{lcccccccc}
    \toprule
    & \multicolumn{2}{c}{HumanEvalFix} & \multicolumn{2}{c}{QuixBugs} & \multicolumn{2}{c}{Mutations} & \multicolumn{2}{c}{AI-written} \\
    \cmidrule(lr){2-3} \cmidrule(lr){4-5} \cmidrule(lr){6-7} \cmidrule(lr){8-9}
    Backbone & Difference & $p$ & Difference & $p$ & Difference & $p$ & Difference & $p$ \\
    \midrule
    LLaDA & +12.8 [+6.1, +19.5] & 0.0003 & +25.9 [+7.4, +44.4] & 0.04 & +3.3 [-0.4, +7.0] & 0.12 & +12.8 [+6.4, +20.5] & 0.002 \\
    Dream-Coder & +3.0 [-4.3, +10.4] & 0.50 & +18.5 [-3.7, +40.7] & 0.18 & -0.7 [-5.2, +3.7] & 0.87 & +16.7 [+9.0, +25.6] & 0.0002 \\
    DiffuCoder & +11.0 [+3.0, +18.9] & 0.01 & +3.7 [-7.4, +14.8] & 1.0 & +0.0 [-5.9, +5.6] & 1.0 & +25.6 [+15.4, +35.9] & 0.00004 \\
    \bottomrule
  \end{tabular}
  \end{adjustbox}
\end{table*}

\end{document}